\documentclass{article}
\usepackage[T1]{fontenc}%
\PassOptionsToPackage{hyphens}{url}\usepackage{spconf,amsmath,booktabs,url,array,graphicx}
\newcommand{\CODEURL}{\url{https://github.com/skiteta/flag2027-beyond-the-bottleneck}}

\title{Pre-bottleneck speaker features with face-supervised LoRA for face--voice association}
\name{Syouya Tobita}
\address{Independent researcher}

\begin{document}
\maketitle

\begin{abstract}
The final bottleneck of speaker-verification (SV) encoders is trained only to separate speakers and may
discard voice cues that a face can predict. On a 157k-speaker w2v-BERT~2.0 SV encoder, its frozen pre-bottleneck statistics plus a LoRA adapter trained with face supervision lower the English cross-validation
EER of our face--voice pair head by 1.06 points on top of the bottleneck embeddings, most on gender-matched trials. In the evaluation of the Face--voice Association across LAnguages and Gender (FLAG)
2027 Challenge, this change alone lowered the mean EER from 18.67\% to 17.80\%, mainly on unheard Bengali, although we exclude speech flagged as
Bengali from all our training.
\end{abstract}

\begin{figure*}[t]
\centering\includegraphics[width=\textwidth]{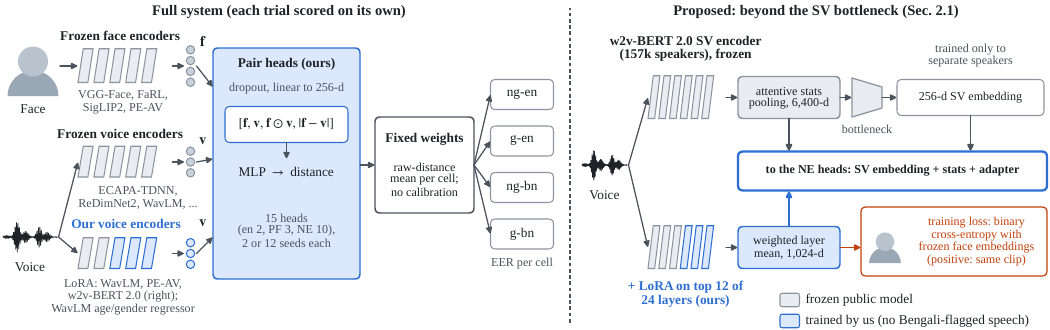}
\caption{Left: system; right: the proposed blocks (Sec.~\ref{sec:main}). Each Bengali cell is 0.5 English-cell ensemble + 0.5 Bengali block.}
\label{fig:system}
\end{figure*}

\section{Introduction}
\label{sec:intro}
Face--voice association asks whether a face and a voice belong to the same person~\cite{seeing,pins,nawaz19}. After the
FAME challenges~\cite{fame24,fame26} on MAV-Celeb~\cite{mavceleb}, the Face--voice Association across LAnguages and Gender (FLAG) 2027
Challenge~\cite{flag} ranks systems by the mean equal
error rate (EER) of four cells on unseen identities: no-gender (ng) and gender-matched (g) trials in English, heard in
training, and in Bengali, unheard. Most systems learn a joint face--voice space---with two fused branches on frozen unimodal
embeddings~\cite{fop,paeff,rfop}, a single shared branch~\cite{sbnet} or maximum class separation as an inductive
bias~\cite{mcs}---or adapt a multimodal foundation model~\cite{farhadipour}. Among the
strongest public voice encoders are SV models, whose final bottleneck may compress away cues that a face predicts (age,
physique) but that do not separate speakers. We find that adding features from before the SV bottleneck, with a face-supervised adapter, lowers the EER
(Sec.~\ref{sec:main}) in a full system (Fig.~\ref{fig:system}) whose own training excludes speech flagged as Bengali.

\section{System}
\label{sec:system}
\subsection{Beyond the SV bottleneck}
\label{sec:main}
The public w2v-BERT~2.0~\cite{seamless} SV encoder of~\cite{w2vbertsv} is trained on 157,548 speakers of five corpora. Its 256-d embedding is a linear map of a 6,400-d attentive-statistics vector
(mean and standard deviation of 128-d adapters on all 25 layers), which we take, frozen, as a feature block.

\textbf{Face-supervised adapter (ours).} LoRA~\cite{lora} ($r{=}16$) on the feed-forward and query/value projections of the
top 12 of its 24 conformer layers (4.7M parameters); the output, a learned softmax-weighted mean of the 25 time-averaged
hidden states (1,024-d), bypasses the SV pooling. Each 2--6\,s VoxCeleb2~\cite{vox2} crop is scored against the frozen face
embeddings (VGG-Face, FaRL, SigLIP2) of its own clip, with binary cross-entropy over all face--voice pairs of a 64-clip batch.

\subsection{Encoders, pair heads and fusion}
\label{sec:heads}
\textbf{Encoders} (Fig.~\ref{fig:system}). Frozen: VGG-Face~\cite{vggface}, FaRL~\cite{farl}, SigLIP2~\cite{siglip2},
PE-AV~\cite{peav}, ECAPA-TDNN~\cite{ecapa}, ReDimNet2~\cite{redimnet}, WavLM~\cite{wavlm} and UniSpeech-SAT~\cite{unisat}
(mean of layers 6--12), the Whisper-large-v3 encoder~\cite{whisper} (layers 10--20, \emph{en} heads only), a wav2vec2
age/gender model~\cite{agegender} and two w2v-BERT~2.0 SV checkpoints~\cite{w2vbertsv}. Ours: the same face-supervised LoRA
on WavLM-large and the PE-AV audio branch (one A100 each; half of PE-AV's positives from another clip of the identity), and a WavLM-large
age/gender regressor trained on VoxCeleb enrichment labels~\cite{voxenrich}.

\textbf{Pair head.} Standardized face and voice blocks undergo input dropout ($p{=}0.9$; $0.8$ in NE) and linear projections to
\mbox{256-d}; an MLP on $[\mathbf f,\mathbf v,\mathbf f\odot\mathbf v,|\mathbf f-\mathbf v|]$ outputs a logit whose negative is
the distance. Binary cross-entropy with 32 in-batch negatives per face, half (PF) or all (NE) from the same dataset$\times$language;
AdamW, one-cycle learning rate $10^{-3}$, batch 256, 20 epochs, 12 seeds averaged (2 for en).

\textbf{Members.} \emph{en} (2): the 70 official identities only. \emph{PF} (3 distinct): plus VoxCeleb2 and, in two, MAV-Celeb
pairs (6.2k--6.4k identities). \emph{NE} (10): official plus non-English external pairs (4.6k--4.8k identities) and the
Sec.~\ref{sec:main} blocks, differing in face encoder, pooled inputs and MAV-Celeb use.

\textbf{Fusion.} Each cell is a fixed weighted mean of raw member distances (Table~\ref{tab:weights}), without score
normalization or calibration. Weights follow fixed rules set on the English folds, partly in the evaluation phase (challenge
FAQ 15), or a priori (the Bengali 0.5 mix of Fig.~\ref{fig:system}), with some Bengali shares chosen among built candidates on the progress leaderboard (FAQ 14); none was fitted to
evaluation data or scores.

\begin{table}[t]
\centering\footnotesize\setlength{\tabcolsep}{2.5pt}
\caption{Fusion weights per cell (sum 1). en: with / without WavLM adapter; PF: 4 slots, 3 distinct heads.}
\label{tab:weights}
\begin{tabular}{@{}lcccc@{}}
\toprule
Members (number) & ng-en & g-en & ng-bn & g-bn \\
\midrule
en (2) & .10/.10 & .10/.10 & .25/.05 & .175/.05 \\
PF (4) & .60 & .60 & .30 & .30 \\
NE, pooled inputs (2) & .20 & .20 & .10 & .10 \\
NE, SigLIP2 g-opt (4) & -- & -- & .30 & .1875 \\
NE, SigLIP2 SO400M (4) & -- & -- & -- & .1875 \\
\bottomrule
\end{tabular}
\end{table}

\begin{table}[t]
\centering\footnotesize\setlength{\tabcolsep}{2.4pt}
\caption{English CV EER (\%) of the NE head (seeds 2,3); $\Delta$: change of the ng/g mean vs.\ row 1, also on fresh
seeds 4,5. $^\dagger$95\% paired identity-bootstrap intervals (ng, g) exclude 0.}
\label{tab:ablation}
\begin{tabular}{@{}lcccc@{}}
\toprule
Voice input of the NE head & ng & g & $\Delta$ s2,3 & $\Delta$ s4,5 \\
\midrule
Both SV embeddings (bottleneck) & 13.09 & 21.10 & -- & -- \\
+ frozen hidden-state mean & 12.92 & 20.56 & $-$0.36 & $-$0.64$^\dagger$ \\
+ frozen pre-bottleneck statistics & 12.69 & 20.39 & $-$0.56 & n/a \\
+ face-supervised adapter & 12.40 & 20.15 & $-$0.82$^\dagger$ & $-$0.98$^\dagger$ \\
+ adapter + statistics (final) & 12.29 & 19.77 & $-$1.06$^\dagger$ & $-$1.25 \\
\bottomrule
\end{tabular}
\end{table}

\section{Experiments}
\label{sec:experiments}
\subsection{Data and training}
\label{sec:data}
Training uses the official 70-identity English set, MAV-Celeb v1--v3 and VoxCeleb2 (first $\le$8\,s and
the middle frame of each clip). Our encoder training never uses the 70 VoxCeleb2 identities that own a clip flagged as Bengali by
Whisper-large-v3 language ID (top language or $P(\text{bn})\ge0.5$) or that VoxCeleb metadata ties to Bengali, nor
clips that VoxLingua107~\cite{voxlingua} labels Assamese/Odia; MAV-Celeb and the official data never train an encoder; head
tables drop the 39 flagged and 71 Assamese clips. Public pretraining may include Bengali.

The w2v-BERT adapter trains on 69,510 clips of 5,759 identities for 6,000 steps (6.1\,h on one NVIDIA RTX PRO 6000 Blackwell Max-Q; AdamW, one-cycle learning rates $10^{-4}$
for LoRA and $10^{-3}$ for the rest, bf16); we keep the best checkpoint by pair EER on 283 held-out identities (step 5,000,
8.6\%).

\subsection{Results}
\label{sec:results}
Table~\ref{tab:ablation} adds each block to an NE head holding both SV embeddings, on five identity-disjoint
folds of the 70 official identities (25,940 trials). Frozen pre-bottleneck features help, face
supervision more, and combining both helps further (not significantly); gains peak on gender-matched trials.

In the evaluation (Table~\ref{tab:results}; 2,326 trials) the 157k-speaker bottleneck embedding barely moved the score,
while the Sec.~\ref{sec:main} blocks gave the largest step ($-$0.87), mostly on Bengali ($-$0.99 ng, $-$1.95 g). Both Table~\ref{tab:results}
changes passed a CV rule fixed before their results; the two blocks were combined after their separate CV readouts and
confirmed on fresh seeds (declared post hoc). We kept a change only if its submission beat our best; 17.80\% is the best of
20 and may be optimistic.

\begin{table}[t]
\centering\footnotesize\setlength{\tabcolsep}{3pt}
\caption{Evaluation-phase EER (\%). Rows change only the 10 NE heads; row 1: rebuild under the Sec.~\ref{sec:data} data rule.}
\label{tab:results}
\begin{tabular}{@{}lccccc@{}}
\toprule
System & ng-en & g-en & ng-bn & g-bn & mean \\
\midrule
Compliant rebuild & 15.82 & 20.67 & 14.71 & 23.74 & 18.74 \\
+ 157k-speaker SV embedding & 15.82 & 20.67 & 14.71 & 23.46 & 18.67 \\
+ adapter and statistics & 15.31 & 20.67 & 13.72 & 21.51 & \textbf{17.80} \\
\bottomrule
\end{tabular}
\end{table}

{\sloppy \textbf{Reproducibility.} Code, weights and model licenses: \CODEURL. Code and weights reproduce the final EERs from the raw
media; retraining at least one seed per head reproduced the checkpoints exactly.\par}

\section{Conclusion}
\label{sec:conclusion}
Pre-bottleneck SV features with a face-supervised adapter gave our largest single evaluation gain; its size on Bengali
is uncertain, as the evaluation set is small.

\bibliographystyle{IEEEbib}
\clearpage
{\footnotesize%

\vspace{6pt}\noindent\textbf{AI use.} The author used AI assistants (Claude, Codex) for coding, runs and writing, and is responsible for all content.\par}
\end{document}